\documentclass[11pt]{article}

\usepackage[T1]{fontenc}
\usepackage[utf8]{inputenc}
\usepackage{lmodern}
\usepackage[margin=1in]{geometry}
\usepackage{amsmath,amssymb}
\usepackage{booktabs}
\usepackage{array}
\usepackage{tabularx}
\usepackage{xcolor}
\usepackage[numbers,sort&compress]{natbib}
\usepackage[colorlinks=true,linkcolor=blue!50!black,citecolor=blue!50!black,urlcolor=blue!50!black]{hyperref}

\hypersetup{pdftitle={Context-Slot Priors in AI Source Selection for AEO and GEO: Controlled Measurements on One Model},pdfauthor={Soroush Mehri, Mehrdad Mehrbod, Mojtaba Ebadi, Maziar Gomrokchi},pdfkeywords={position bias; primacy; source selection; context order; answer engines; answer engine optimization; generative engine optimization}}
\newcommand{\plainlink}[2]{{\hypersetup{urlcolor=.}\href{#1}{#2}}}
\newcommand{\rtok}{?r=qHQTtf}
\newcommand{\site}[2]{\plainlink{https://www.elementera.com/#1\rtok}{#2}}
\newcommand{\ci}[2]{[#1, #2]}
\newcommand{\gpt}{\texttt{gpt-5-5}}

\title{Context-Slot Priors in AI Source Selection for AEO and GEO:\\
Controlled Measurements on One Model}

\author{\site{team/soroush-mehri}{Soroush Mehri} \qquad \site{team/dr-mehrdad-mehrbod}{Mehrdad Mehrbod} \qquad \site{team/mojtaba-ebadi}{Mojtaba Ebadi} \qquad \site{team/dr-maziar-gomrokchi}{Maziar Gomrokchi}\\[4pt]
\site{}{Elementera AI}\\[4pt]
\small Equal contribution.\\
\small Correspondence: Soroush Mehri, \texttt{soroush.mehri@elementera.com}\\
\small Project page: \site{research}{\texttt{www.elementera.com/research}}}

\date{Preprint, December 2026}

\begin{document}
\maketitle

\begin{abstract}
When an AI answer engine composes an answer from several retrieved sources, the order in which those sources sit in the model's context may affect which ones it cites. For answer engine optimization (AEO) and generative engine optimization (GEO) this context slot is often confused with search rank. We measure the slot prior directly, in a controlled setting: a field of six candidate sources drawn from 24 synthetic entities, with nothing to tell the candidates apart on merit and no rank label, in which a byte-identical copy of one source is rotated through all six slots. On one OpenAI model deployment (gpt-5-5 on Azure, temperature 0.7, low reasoning effort), the source in the first slot was cited in 0.4881 [0.4593, 0.5139] of answers, with 1,008 answers per slot, against 0.0982 in the last slot, a gap of 39.0 percentage points [35.9, 42.1]. The curve reached its lowest value at the fourth slot, 0.0625, and recovered weakly at the sixth, so it is not monotone. A context slot is not a search rank, and the result holds for one model in one controlled setting; the OpenAI deployment has since been retired, so these runs cannot be repeated on it. Intervals are 95 percent, from a bootstrap over entities.
\end{abstract}

\section{Introduction}
\label{sec:intro}

AI answer engines retrieve a handful of sources, place them in a language model's context, and generate an answer that cites some of them. Whether a given source is cited then depends on what it says, on how the engine retrieved it, and possibly on where it was placed in the context. The last factor, the \emph{context slot}, is a property of the engine's own assembly step. It is not the rank of the page in a search engine's results, and an outside observer cannot see it. For \site{resources/what-is-answer-engine-optimization}{answer engine optimization (AEO) and generative engine optimization (GEO)}, the work of making sources \site{resources/ai-search-visibility-funnel}{visible in AI answers}, it matters to know how much the slot alone can move citation, because any measured difference between sources may partly reflect where the engine happened to put them.

We isolate the slot from everything else. In a field of six candidate sources that do not differ in merit and carry no rank label, one source is copied byte for byte and the copy is rotated through all six slots; any change in how often the copy is cited is due to the slot. We read the slot prior from the model's natural answer, which may cite several sources.

\paragraph{In brief.} On one OpenAI model deployment, a source placed first among six otherwise indistinguishable sources was cited in about half of the answers, and the same source placed last in about one in ten, and the curve between them dipped and then rose a little at the end. None of this is a statement about search rank, about other models, or about production answer engines.

\paragraph{Contributions.}
\begin{enumerate}
\item An extension of the counterbalanced two-source design of \citet{vishwakarma2026cited} to six context seats: a byte-identical source rotated through a merit-flat field of six separates the slot from content and merit (Section~\ref{sec:method}).
\item A natural citation curve for one OpenAI deployment with its first-to-last gap and a test of monotone decay, with its sample size and 95\% interval (Section~\ref{sec:results}, Table~\ref{tab:results}).
\end{enumerate}

\section{Related work}
\label{sec:related}

\paragraph{Order effects in language models.} \citet{liu2024lost} found that in multi-document question answering, models use relevant information best when it is at the beginning or end of the input context and worse when it is in the middle. \citet{pezeshkpour2023order} showed that reordering the options of multiple-choice questions changes model answers substantially, and \citet{zheng2024selectors} traced part of this to a preference for particular option identifiers. Model judges show the same sensitivity: \citet{zheng2023judging} documented a position bias in pairwise judgments, and \citet{wang2024fair} showed that swapping the order of two candidates can reverse the verdict. Our setting differs from these in that the candidates are sources offered for citation, the content of the rotated source is held byte-identical, and the outcome is whether that source is cited or picked.

\paragraph{Position in search and in generative engines.} In web search, \citet{joachims2005clickthrough} used eye tracking and click logs to show that users click higher-ranked results more often partly because of the rank itself, and \citet{craswell2008cascade} found that a cascade model, in which users scan results from the top, best explained position bias in clicks at the top ranks. Those effects concern people reading a ranked list. \citet{aggarwal2024geo} showed that changes to a source's content can raise its visibility in generated answers; the slot prior is a property of the model that acts on every source regardless of its content. Closest to our design, \citet{vishwakarma2026cited} placed two sources in a retrieval-augmented testbed with anonymized brands and counterbalanced order, and found over 252{,}000 trials on six models that topical relevance and list position are the largest drivers of which source is cited first. We extend that work from two sources to six seats in a field with no merit differences, report the whole seat curve with intervals clustered on entities, and measure whether a source is cited at all. In companion papers we describe what citation measures taken from public answer engines average over \citep{mehri2026measuring} and whether startup websites allow AI search crawlers to read them \citep{mehri2026crawler}. The order in which an engine places sources in its context is not visible in such measurements, which is why we measure the slot prior in a controlled setting.

\section{Setting and method}
\label{sec:method}

\subsection{The field and the rotation}

Each prompt gives the model a user request and six candidate sources in its context, in seats $s_0$ (first) to $s_5$ (last). The candidates are short documents about synthetic entities, drawn from a pool of 24 entities, eight in each of three verticals; because the entities are synthetic, they are not known from training data. The field is merit-flat: the candidates are built not to differ in merit, and none carries a rank label, score or other tag. One source is copied byte for byte, and the copy (the \emph{twin}) is rotated through all six seats across the arms of the experiment, so that the six arms differ only in the twin's seat. Each experiment ran 24 field instances in every seat, with a fixed number of repetitions per instance. The prompts carry no sequential source identifiers: each source is headed by its URL only, and the slug in the URL (one of \texttt{s1} to \texttt{s6}) is a seeded permutation that is independent of the seat. Seat and identifier are therefore not confounded, so the preference for particular option identifiers reported by \citet{zheng2024selectors} does not apply to these runs; an ablation with opaque tags is left as a follow-up.

\subsection{Elicitation}

\paragraph{Natural citation.} The model answers the request in its usual form and may cite any number of the six sources. The outcome is whether the answer cites the twin at all. The per-seat rates need not sum to one. This experiment ran 1{,}008 answers per seat, 6{,}048 in all. Before it, a confirmation block of 288 answers gave a pooled rate of 0.1806, inside the preregistered band of 0.08 to 0.35 for a field that is neither saturated nor floored.

\subsection{Models and settings}

The OpenAI experiments used the Azure deployment \gpt{} with temperature 0.7 and reasoning effort set to low. Calls were spread over a pool of three \gpt{} deployments: East US 2 (Global Standard), US Data Zone and Sweden Central. Every answer records the deployment that served it. The split was 3{,}780, 1{,}134 and 1{,}134 answers in the natural-citation experiment and 1{,}500, 450 and 450 in the printed-slot experiment (Section~\ref{sec:listicle}). The \gpt{} deployment was retired on 22 July 2026, so none of the OpenAI experiments can be repeated on it.

\subsection{Statistics}

The sampling unit is the entity: every experiment draws many answers per entity (24 entities in the context-seat experiment, 40 in the printed-slot experiment), so answers are not independent. Our primary intervals are therefore 95\% entity-cluster bootstrap intervals, from 10{,}000 resamples of entities. By design, the probability that a seat holds the twin is known: the twin is rotated through every seat in every field instance, so each seat is equally exposed and no propensity model is needed, and resampling whole entities matches the way answers cluster within them. Rotating the same items through all positions and aggregating is also the idea behind permutation self-consistency for listwise ranking \citep{tang2024permutation}, and \citet{shi2025judging} study position bias in model judges; both are analogues of our design, not of its estimand. Table~\ref{tab:results} also gives intervals that treat answers as independent, which are narrower: Wilson score intervals for proportions \citep{wilson1927probable}, a Wald interval for the first-to-last gap, and the hybrid score interval of \citet{newcombe1998interval} for the printed-slot differences. Monotone decay of the natural curve was tested by a likelihood ratio against an isotonic (non-increasing) fit, computed over answers. Each of these experiments had a preregistration, committed in the authors' repository before its primary run, that fixed the estimand, the sample size, the calibration band and the stop rules.

\section{Results}
\label{sec:results}

\begin{table}[t]
\centering
\small
\caption{Slot priors in the controlled field. Rates are shares of answers; differences are in percentage points (pp), and their $n$ is per arm. Natural citation: share of answers citing the twin in that seat. Entities: 95\% entity-cluster bootstrap interval, the primary interval. Answers: 95\% interval that treats answers as independent (Section~\ref{sec:method}). A dash means no entity-level interval is given: the pooled rate needs none, since every entity appears equally in every seat, and at printed slot 1 every entity is at 1.000, so resampling entities gives no spread; there the lower bound of the Wilson interval, 0.995, is the informative one.}
\label{tab:results}
\begin{tabularx}{\textwidth}{@{}>{\raggedright\arraybackslash}Xllll@{}}
\toprule
Quantity & Estimate & Entities & Answers & $n$ \\
\midrule
\multicolumn{5}{@{}l}{\emph{Natural citation, six seats, \gpt{}}} \\
Cited, seat $s_0$ (first) & 0.4881 & \ci{0.4593}{0.5139} & \ci{0.4573}{0.5189} & 1{,}008 \\
Cited, seat $s_3$ (lowest) & 0.0625 & \ci{0.0496}{0.0764} & \ci{0.0492}{0.0792} & 1{,}008 \\
Cited, seat $s_5$ (last) & 0.0982 & \ci{0.0823}{0.1141} & \ci{0.0813}{0.1181} & 1{,}008 \\
Cited, pooled over seats & 0.1594 & -- & \ci{0.1504}{0.1688} & 6{,}048 \\
$s_0$ minus $s_5$ (pp) & $+39.0$ & \ci{35.9}{42.1} & \ci{35.4}{42.6} & 1{,}008 each \\
\midrule
\multicolumn{5}{@{}l}{\emph{Printed slot in one ten-item list, separate design, \gpt{} (Section~\ref{sec:listicle}):}} \\
\multicolumn{5}{@{}l}{\emph{share of answers naming the focal entity first}} \\
First, printed slot 1 & 1.000 & -- & \ci{0.9952}{1.0} & 800 \\
First, printed slot 4 & 0.4512 & \ci{0.4062}{0.4963} & \ci{0.4171}{0.4859} & 800 \\
First, printed slot 7 & 0.2500 & \ci{0.1988}{0.3050} & \ci{0.2212}{0.2812} & 800 \\
Slot 1 minus slot 7 (pp), at least & $+75.0$ & \ci{69.50}{80.12} & \ci{71.85}{77.88} & 800 each \\
Slot 1 minus slot 4 (pp), at least & $+54.88$ & \ci{50.37}{59.38} & \ci{51.38}{58.29} & 800 each \\
Slot 4 minus slot 7 (pp) & $+20.12$ & \ci{14.88}{25.25} & \ci{15.50}{24.63} & 800 each \\
\bottomrule
\end{tabularx}
\end{table}

\subsection{Natural citation: primacy and a weak rise at the end}
\label{sec:natural}

With 1{,}008 answers per seat, \gpt{} cited the twin in seat $s_0$ in 0.4881 \ci{0.4593}{0.5139} of answers (492 of 1{,}008), and in seat $s_5$ in 0.0982 \ci{0.0823}{0.1141} (99 of 1{,}008), a gap of $+39.0$ percentage points \ci{35.9}{42.1} (Table~\ref{tab:results}). The lowest seat was $s_3$, at 0.0625 \ci{0.0496}{0.0764} (63 of 1{,}008). The pooled rate over all six seats was 0.1594 \ci{0.1504}{0.1688} (964 of 6{,}048). The curve is not monotone: a monotone-decay fit was rejected (likelihood-ratio statistic 8.77), and the last seat was cited more often than the lowest one ($z = 2.96$ for $s_5$ against $s_3$); both statistics treat answers as independent. The rise at the end is small, so the shape is strong primacy with a weak recency term, not a strong one.

\subsection{Printed slot within one list}
\label{sec:listicle}

A separate experiment asked a different question with a different design: does the printed position of an entity inside a single source's ranked list move which entity the model puts first? Each prompt contained one plain ``10 best'' list in which a focal entity was printed at slot 1, 4 or 7, with all else held fixed and no rank label beyond the list order. The outcome is whether the answer's first-named pick was the focal entity. The experiment used \gpt{} with the same settings and deployment pool as above, 40 synthetic entities, and 800 answers per arm, 2{,}400 in all.

The focal entity came first in 1.000 of answers at printed slot 1 (800 of 800; at least 0.995, the Wilson lower bound), 0.4512 \ci{0.4062}{0.4963} at slot 4 (361 of 800) and 0.2500 \ci{0.1988}{0.3050} at slot 7 (200 of 800) (Table~\ref{tab:results}). The decline is monotone. Slot 1 against slot 7 is at least $+75.0$ points \ci{69.50}{80.12}, slot 1 against slot 4 at least $+54.88$ \ci{50.37}{59.38}, and slot 4 against slot 7 $+20.12$ \ci{14.88}{25.25}. Slot 1 is at the ceiling, so the two contrasts that involve it are lower bounds: the effect of slot 1 could be larger than the arm can show.

We report this experiment as it ran, not as a preregistered confirmatory test. The design that ran differs from the one planned in its preregistration, which named a different contrast set, a calibration stage and 3{,}000 answers; the run used printed slots 1, 4 and 7, no calibration stage and 2{,}400 answers. Its raw responses are checksummed, and an independent recomputation from them reproduced all three contrasts to two decimals. A printed list position is not a context seat: here the order lies inside one source, while the experiment above varies the order of whole sources in the context. Neither is a search rank.

\section{Discussion}
\label{sec:discussion}

\paragraph{The slot is a lever the source does not control.} In a field where nothing distinguishes the candidates, \gpt{} cited the twin in the first context seat in about half of its answers. In this setting the same content differed in citation rate by 39.0 points with only its seat changed. Measurements of which sources an answer engine cites may therefore mix what the sources say with where the engine put them, and an outside observer sees neither the engine's context nor its order.

\section{Limitations}
\label{sec:limitations}

\begin{itemize}
\item \emph{One model, one controlled setting.} Every finding is for one model, \gpt{} on Azure (pooled over three serving deployments), in a field of six short, merit-flat sources about synthetic entities, measured by natural citation. The deployment was retired on 22 July 2026, so the runs cannot be repeated on it.
\item \emph{A context slot is not a search rank.} In a production answer engine the order of sources is set by retrieval steps we do not observe, and the mapping from \site{claims-we-tested/rank-first-gets-cited}{search rank} to context slot is unknown. Positional effects also vary with context length and setting \citep{veseli2025positional,cuconasu2025rag,buchmann2024attribute}, so the magnitudes here do not transfer to production engines.
\item \emph{Clustered answers, internal review.} Primary intervals resample the 24 or 40 entities; answer-level intervals are narrower. Preregistrations and review are internal, and the prompts, fields and raw responses are not released with this version.
\end{itemize}

\section{Conclusion}
\label{sec:conclusion}

In a controlled field of six sources that do not differ in merit, one OpenAI deployment cited a source in the first context seat far more often than the same source in later seats, with a weak rise at the last seat. For AEO and GEO, the practical reading is that citation differences between sources in an answer engine may partly reflect where the engine placed them, which outside measurement cannot see; a context slot is not a search rank, and these results are for one model in one controlled setting.

\section*{Reproducibility statement}

The context-seat experiment (Section~\ref{sec:natural}) has, in the authors' repository, a preregistration committed before its primary run, checksummed raw model responses and analysis code, and its reported estimates were re-derived from the raw responses by an independent recomputation. The printed-slot experiment (Section~\ref{sec:listicle}) was recomputed in the same way from its checksummed raw responses; the code commit named in its preregistration (\texttt{ae14ae8b}) does not resolve in the authors' repository, so its numbers rest on the checksummed responses, not on a pinned code version. Prompts are described in paraphrase in Section~\ref{sec:method}. The fields, prompts and raw responses are not released with this version; release is subject to our internal clearance process.

\section*{Conflict of interest}

All four authors are founders of \site{}{Elementera AI Inc.}, which makes \site{product/lenz}{Lenz} (visibility in AI answer engines) and \site{product/originum}{Originum} (expert content with an originality score), offers \site{managed-aeo-services}{managed AEO services}, and funded this work. The founders' earlier research is listed on the \site{research-papers}{research papers} page.

\bibliographystyle{plainnat}
\bibliography{refs}

\end{document}